\documentclass[10pt]{article}

\usepackage[T1]{fontenc}
\usepackage[utf8]{inputenc}
\usepackage{lmodern}
\usepackage{microtype}
\usepackage[margin=0.85in]{geometry}
\usepackage{amsmath,amssymb}
\usepackage{booktabs}
\usepackage{graphicx}
\usepackage{siunitx}
\usepackage{algorithm}
\usepackage[noend]{algpseudocode}
\usepackage{xcolor}
\usepackage{url}
\usepackage[hidelinks]{hyperref}
\usepackage{caption}

\newcommand{\npx}{n_{\mathrm{px}}}
\newcommand{\code}[1]{\texttt{#1}}

\title{Faster Mask-Aware Label Assignment for YOLO Instance Segmentation\\without Changing a Single Bit}
\author{Hao-Ting Lee\\Independent Researcher\\\texttt{justin.lee@dst-justin.com}}
\date{}

\begin{document}
\maketitle

\begin{abstract}
Mask-aware label assignment in Ultralytics YOLO decodes and compares predicted masks, creating large temporaries. We describe a crop-window method with bit-identical output to the original on the same hardware and software stack. It preserves the operands, shape and chunking of the logit matrix product. It uses exact counts after thresholding and cropping, restricted to box windows or computed by a dense route when needed. The supported domain requires boolean ground-truth masks and grids of at most $2^{24}$ pixels. Grid coordinates must be exactly representable in the box data type, and autocasting must be disabled outside CUDA. Other inputs use the original method. Synthetic timings use an RTX 5080 at 640 px and batch 8 with automatic mixed precision. Large calls take 5.6 ms versus 7.8 ms for the current Ultralytics implementation and 12.8 ms for the original. Small calls take 2.0 versus 6.1 and 9.9 ms, respectively. The peak allocation increase for large calls falls from 780 to 553 MiB relative to the current implementation. The equality claim does not extend across machines. GB10 tests find no mismatches in 615 suite runs and 1680 adversarial calls. An earlier chunking scheme failed 33 of 90 cancellation-prone CUDA tests. Replayed Common Objects in Context (COCO) calls from yolo26n-seg at this setting take 1.88 ms versus 3.42 ms for the current implementation and 5.33 ms for the original. Three-epoch fine-tuning matches metrics and checkpoint tensors. A separate upstream implementation on SpaceNet 7 reduces replay time from 7.59 to 3.12 ms, with identical outputs, losses and checkpoints. Every route uses five host synchronizations per call. At 224 px, batch 8 with automatic mixed precision, small calls take 1.175 times as long as the current implementation.
\end{abstract}

\section{Introduction}

Task-aligned assignment~\cite{feng2021tood} ranks candidate anchors by the product of classification score and localization quality. For instance segmentation, the localization quality can include the intersection over union (IoU) of masks. Mask-aware IoU (maIoU)~\cite{oksuz2021maiou} showed that adding mask information to anchor assignment helps real-time instance segmentation. Ultralytics added a mask-IoU-aware task-aligned assigner for YOLO26-seg~\cite{jocher2026yolo26} in release 8.4.190~\cite{ultralytics2026pr26773}. The overlap for a pair is the mean of a box term (Complete IoU, or CIoU~\cite{zheng2020diou} clamped at zero) and the IoU of the binarized, box-cropped predicted mask with the ground-truth mask, computed for each ground truth's $3k$ best pairs by box metric, where k is the anchor quota per ground truth.

The mask term is expensive. Predicted masks are not stored; they are linear combinations of prototype masks~\cite{bolya2019yolact}. Each selected anchor's mask must be decoded over the full prototype grid ($\npx = m_h m_w$ pixels, e.g.\ $160^2$ at 640\,px input) before it is thresholded, cropped to its box and compared. For small objects, most of these pixels lie outside the box and are zeroed by the crop. In addition, the reference code summed a boolean tensor of shape (chunk, $m$, $\npx$), which PyTorch promotes to int64. This creates a large temporary whose size changes with the number of distinct selected anchors $m$. The author reported allocator growth upstream and submitted a one-line fix, merged as pull request \#27435.\footnote{\url{https://github.com/ultralytics/ultralytics/pull/27435}} The one-line fix uses single-precision (FP32) accumulation for the predicted-mask area but retains the full-grid threshold, crop and cast temporaries.

We describe the \emph{crop-window method}, labelled \emph{Crop-window} in tables. It preserves the full-grid logit product and restricts the thresholding and counting that follow to each predicted box window when that route is selected. We distribute it as a single-file replacement for the assigner method. We call the pre-fix Ultralytics 8.4.220 implementation \emph{Original} and the same version with the one-line fix \emph{Fixed}. Table~\ref{tab:train} shows that Original's reserve grows during training on the RTX 5080.

The implementation inside Ultralytics is pull request (PR) \#27495, commit \code{5651bdbf2}, which addresses issue \#27494.\footnote{\url{https://github.com/ultralytics/ultralytics/pull/27495}} For the upstream-PR comparison, \emph{Main} denotes the Ultralytics main branch at \code{d0a5f04} (8.4.225), which already includes the same one-line fix. \emph{PR} denotes the measured commit of that pull request, labelled ``PR v3'' in the raw results. The standalone rerun compares Crop-window with Original and Fixed; the upstream-PR runs compare PR with Main.

Our contributions are:
\begin{itemize}
  \item A \emph{crop-window} implementation of mask-IoU assignment that decodes each selected anchor once, counts predicted area and intersections only inside each anchor's integer crop window, and only for the selected pairs, with a dense row-block path for eligible half-precision (FP16) logits (Sec.~\ref{sec:method}).
  \item An exactness argument that does not rely on numerical tolerance: the logit GEMM (general matrix multiply) keeps the upstream operands, shape and chunking, and all later steps are exact integer arithmetic. A memory tier, an element budget chosen from free memory, sizes only counting workspaces, never the GEMM. Calls outside the domain where the argument holds fall back to Original (Sec.~\ref{sec:exact}).
  \item An account of a failure mode: letting a memory-dependent chunking scheme use the memory tier to change the GEMM chunking flipped output bits on GB10 despite earlier end-to-end equality checks (Sec.~\ref{sec:pitfall}).
  \item Measurements of per-call time and peak memory, training memory, and training-loss equality on synthetic data, and per-call equality, time and memory plus end-to-end equality on Common Objects in Context (COCO) val2017 images. A separate upstream-PR comparison evaluates replay cost, training speed and equality on SpaceNet 7 building footprints (Sec.~\ref{sec:exp}).
\end{itemize}
This implementation optimizes an existing assignment rule while preserving exact equivalence; it does not introduce a new assignment method. Restricting mask counts to a box is not new (maIoU counts ground-truth mask pixels inside anchor boxes with integral images~\cite{oksuz2021maiou}); we restrict the thresholding and counting of the \emph{predicted} mask, whose values depend on each anchor. Its decode is kept at full size for exactness, and the result remains bit-identical to the dense computation.

\section{Background}
\label{sec:background}

\paragraph{Task-aligned assignment.} For each ground truth $g$ and anchor $a$ inside it, the task-aligned assigner~\cite{feng2021tood} computes an alignment metric $t = s^{\alpha} u^{\beta}$ from the class score $s$ and an overlap $u$, and takes the top-$k$ anchors per ground truth as positives. The segmentation variant in Ultralytics~\cite{ultralytics2026pr26773} replaces $u$ by $(\mathrm{IoU}_{\mathrm{box}} + \mathrm{IoU}_{\mathrm{mask}})/2$, where $\mathrm{IoU}_{\mathrm{box}}$ is the Complete IoU (CIoU)~\cite{zheng2020diou} clamped at zero and $\mathrm{IoU}_{\mathrm{mask}}$ is computed only for a shortlist, each ground truth's $3k$ best pairs by box metric, and is zero otherwise; the positives are then the top $k$ by the combined metric. It is called twice per step ($k=10$ one-to-many, $k=7$ one-to-one).

\paragraph{Prototype masks.} Following YOLACT~\cite{bolya2019yolact,bolya2022yolactpp}, the network predicts, per image, a set of $n_m$ prototypes $P \in \mathbb{R}^{n_m \times m_h \times m_w}$ and, per anchor, a coefficient vector $c_a \in \mathbb{R}^{n_m}$. The predicted mask logits are $L_a = c_a^\top P$, and the binary mask is $[L_a > 0]$.

\paragraph{The reference computation.} Ultralytics~8.4.220 (Algorithm~\ref{alg:ref}) collects the distinct selected anchors per image, packs their coefficients into a zero-padded tensor of shape (batch, $m_{\max}$, $n_m$) with images sorted by anchor count, and processes images in chunks. A chunk starting at image rank $i$ uses $m = $ that image's anchor count and holds $\max(1, \lfloor 2^{27} / (m \npx) \rfloor)$ images. For each chunk, it computes the logits with one batched product, thresholds them, applies \code{crop\_mask}, and computes intersections as sums of FP16 products (FP32 off CUDA) over 2048-pixel blocks, accumulated in FP32, inside \code{autocast(False)}, which disables CUDA autocast only. This is Original; Ultralytics 8.4.226 includes the same area fix as Fixed and returns the same bits.

\paragraph{\code{crop\_mask}.} Given real-valued box coordinates $(x_1,y_1,x_2,y_2)$ in prototype pixels, \code{crop\_mask} keeps pixel column $x$ iff $x_1 \le x < x_2$ and row $y$ iff $y_1 \le y < y_2$. For integer $x$ this is equivalent to $\lceil x_1 \rceil \le x \le \lceil x_2 \rceil - 1$. Every predicted mask is therefore zero outside an integer window $W_a$ of $w_a \times h_a$ pixels that can be computed from the box alone. Two details of upstream matter here. First, the boxes scaled by \code{mask\_scale} are stored in the box dtype, and \code{crop\_mask} builds its pixel coordinates in that dtype, so the equivalence holds only if every grid coordinate is exactly representable in it: always for FP32 and double precision (FP64) on grids of at most $2^{24}$ pixels, but only up to a grid side of 2048 for FP16 and 256 for bfloat16 (BF16). Second, under CPU or Metal Performance Shaders (MPS) autocast the intersection product is rounded to low precision, which integer counting does not reproduce.

\begin{algorithm}[t]
\caption{Reference mask-IoU computation (Ultralytics 8.4.220, simplified)}
\label{alg:ref}
\begin{algorithmic}[1]
\State pack coefficients $C$ (batch, $m_{\max}$, $n_m$), boxes; sort images by anchor count
\For{each chunk $S$ of images (budget $2^{27}$ mask pixels, $m$ = count of its first image)}
  \State $L \gets C[S, :m] \, P[S]$ \Comment{the only floating-point step}
  \State $M \gets \text{crop\_mask}(L > 0)$ \Comment{(chunk, $m$, $\npx$) bool}
  \State $I \gets \sum_{\text{2048-px blocks}} G \, M^\top$ in FP16, accumulated in FP32
  \State $U \gets |G| + |M| - I$; \quad $\mathrm{IoU} \gets I / \max(U, 1)$ \Comment{$|M|$: int64 sum before Fixed}
\EndFor
\end{algorithmic}
\end{algorithm}

\section{Method}
\label{sec:method}

The crop-window method keeps the signature and output of \code{SegTaskAlignedAssigner.pair\_overlaps} (Algorithm~\ref{alg:ours}). Its single-file implementation checks the installed source by hash and leaves Original in place if the hash is unrecognized. On every call it first checks, from shapes and dtypes only (no device synchronization), that the call lies in the \emph{supported domain}: boolean ground-truth masks, a grid of at most $2^{24}$ pixels, a floating-point box dtype to which \code{mask\_scale} promotes and that represents every grid coordinate exactly, and no autocast on a non-CUDA device. Outside this domain it calls Original, so that the output still matches; inside it, the argument of Sec.~\ref{sec:exact} applies.

\begin{algorithm}[t]
\caption{Crop-window mask IoU (crop-window method, simplified)}
\label{alg:ours}
\begin{algorithmic}[1]
\If{the call is outside the supported domain} \Return Original \EndIf
\State select pairs and distinct anchors exactly as upstream; pack $C$ as upstream
\State $\mathit{windows} \gets (K\npx > 3\cdot 2^{23})$
\If{$\mathit{windows}$}
  \State compute integer windows $W_a$; $\mathit{work} \gets \sum_a |W_a| + \sum_{(g,a)} |W_a|$
\EndIf
\State one host transfer: per-image anchor counts, and, if computed, per-image window sums and pair-window sum
\State chunks $\gets$ upstream rule (budget $2^{27}$, independent of free memory)
\State query memory tier $b\in\{23,\ldots,27\}$ only when sizing a counting workspace
\If{no windows were computed \textbf{or} $K\npx \le 4\,\mathit{work}$} \Comment{dense route}

  \For{each chunk}
    \State $L \gets C[S,:m]\,P[S]$ \Comment{same operands and shape as upstream}
    \State $G\gets$ padded ground-truth slot count per image (the batch maximum)
    \If{$L$ is FP16 \textbf{and} $G\le64$ \textbf{and} $m\npx \ge 2^{20}$ \textbf{and} $m_w \le 2048$ \textbf{and} $\npx < 2^{24}$}
      \State row-block: in place $L \gets [L > \text{column threshold}]$; per-row counts by \code{bmm} of $[G; \mathbf{1}]$ rows with $L$ rows;
      \State \hspace{1em} multiply by row mask, sum rows in FP32 $\Rightarrow I$ and $|M|$
    \Else
      \State plain dense: $M\gets[L>0]$; free $L$; $M\gets\text{crop\_mask}(M)$
      \State intersections in 2048-px FP16 blocks (FP32 off CUDA); $|M|$ in FP32
    \EndIf
  \EndFor
\Else \Comment{window route}
  \State plan packed pixel runs on the device with \code{searchsorted}
  \For{each chunk}
    \State $L \gets C[S,:m]\,P[S]$ \Comment{same operands and shape as upstream}
    \For{device-planned runs of at most $2^{b-5}$ anchor-window pixels}
      \State gather $L$ at the window pixels (int32 or int64 flat indices); $\mathit{win} \gets [L>0]$; $|M_a|$ by int32 prefix sums
    \EndFor
  \EndFor
  \For{device-planned runs of at most $2^{b-5}$ pair-window pixels}
    \State gather $G$ and $\mathit{win}$ at the pair's window; $I \gets$ int32 prefix sums of the AND
  \EndFor
  \State compute $|G|$ for all masks in chunks of $\max(1,\lfloor 2^b/\npx\rfloor)$ masks; gather for selected pairs
\EndIf
\State $\mathrm{IoU}_{\mathrm{mask}} \gets I / \max(|G| + |M| - I, 1)$; return $(\mathrm{IoU}_{\mathrm{box}} + \mathrm{IoU}_{\mathrm{mask}})/2$
\end{algorithmic}
\end{algorithm}

\subsection{Selected pairs and crop windows}

As in upstream, each distinct selected anchor is decoded once, regardless of how many ground truths select it. For anchor $a$, the window $W_a$ is the integer pixel range kept by \code{crop\_mask}, computed from the scaled box rounded to the box dtype as upstream stores it, and clamped to the grid; NaN coordinates map to an empty window. The predicted area $|M_a|$ is the number of positive logits in $W_a$, and the intersection of pair $(g,a)$ is the number of pixels in $W_a$ where both the logit is positive and $G_g$ is nonzero. Pixels outside $W_a$ contribute zero to both, so these counts equal the counts over the full grid after \code{crop\_mask}.

The crop-window method packs anchor windows contiguously without padding. The helper \code{\_window\_offsets} uses \code{searchsorted} over cumulative window sizes to map each packed pixel to its window and grid offset. Runs contain at most $2^{b-5}$ pixels and can split a window. The helper \code{\_window\_counts} obtains per-window counts by differences of int32 prefix sums. At the largest memory tier a run contains at most $2^{22}$ pixels, so these sums are exact. Flat indices use int32 when every index and running offset fits, and int64 otherwise. Areas are computed for all ground-truth masks in chunks of $\max(1,\lfloor2^b/\npx\rfloor)$ masks, then gathered for the selected pairs. Each chunk contains at most $2^b$ elements unless a single mask exceeds that budget. This avoids a further \code{unique} operation and its synchronization. Each chunk's logits are freed after its windows are counted.

\subsection{Route choice}\label{sec:route}

Let $K$ denote the number of distinct selected anchors and $\mathit{work}$ the sum of window pixels over both distinct anchors and selected pairs. Windows are computed only when $K\npx > 3\cdot2^{23}$ anchor pixels. The implementation takes the dense route when no windows were computed or when $K\npx \le 4\,\mathit{work}$; otherwise it takes the crop-window route. The decision is made once per call. The per-image window sums and pair-window sum share the host transfer of the per-image anchor counts, so route selection adds no synchronization. Workload names in the experiments describe synthetic input families rather than defining route boundaries.

\subsection{Dense route and row blocks}

The plain dense route uses Fixed, with the logits freed before the crop. When the logits are FP16 under CUDA automatic mixed precision (AMP) and the chunk is large, a row-block variant replaces the crop and the intersection loop. The box crop is separable: the column condition is applied together with the threshold in one in-place pass, $L \gets [L > \theta_{\mathrm{col}}]$ with $\theta_{\mathrm{col}} = 0$ inside the box columns and $+\infty$ outside, leaving 0/1 values in $L$'s buffer. For each image and each block of grid rows, a batched product of the ground-truth rows with the predicted rows gives, for every (ground truth, anchor, row) triple, the number of overlapping pixels in that row. These per-row counts are at most $m_w \le 2048$ and therefore exact in FP16. They are multiplied by each anchor's 0/1 row mask (the row crop) and summed over rows in FP32, which is exact within the supported grid bound. An extra all-ones row stacked under the ground truths yields the cropped predicted area from the same product, an instance of the checksum-row idea~\cite{huang1984abft}. The row-block variant is used only for FP16 logits with $G\le64$ ground-truth slots per image (the batch maximum), $m\npx\ge2^{20}$, $m_w\le2048$ and $\npx<2^{24}$. BF16 is excluded because its larger row counts are not exact; FP32 logits use the plain dense code. Ground-truth rows are filled with slice indices per chunk, avoiding scalar device indices that would synchronize the host.

\subsection{Host synchronization}
\label{sec:sync}

The crop-window method, \code{pair\_overlaps\_patch.py} (SHA-256 prefix \code{eb84ad6ce01aa76d}), implements the same algorithm as PR. It retains the upstream device-to-host reads for selection and packing: \code{nonzero}, \code{unique}, \code{bincount}, and the anchor counts. One transfer carries the per-image anchor counts and, when computed, the per-image window sums and pair-window sum. Crop runs are planned on the device, rather than by copying offsets to the host. Free memory is queried at most once per call and only when needed to size a workspace. Measurements on real dumps and synthetic cases found five stream synchronizations per call on every route, equal to both Original and Fixed; all outputs were equal.

\paragraph{Optimization history.} The previous file (\code{d0a500d3ec1223e2}) used six synchronizations on plain dense calls, a median of seven (range seven to fourteen) on row-block calls, and a median of thirteen on window calls (range six to thirteen in FP32 and thirteen to fourteen under AMP). The crop-window method uses five throughout. On the same RTX 5080 synthetic queue, per-call time fell from 18.0 to 7.0\,ms for tiny objects at batch 8 under AMP, from 4.1 to 2.7\,ms for small objects at batch 8 in FP32, and from 4.8 to 3.4\,ms for medium objects at batch 32 under AMP. Peak allocation for large objects at 1280\,px and batch 16 in FP32 fell from 1551 to 999\,MiB.

\subsection{Exactness}
\label{sec:exact}

\paragraph{Proposition.} Suppose that (i) the call lies in the supported domain (Sec.~\ref{sec:method}); (ii) the ground-truth masks are boolean; and (iii) both methods receive the same inputs on the same machine, software stack and execution settings (math mode, stream, cuBLAS workspace), so that the shared selection code returns the same pairs and a matrix product with the same operands and shape returns the same bits. Then the crop-window method returns a tensor with the same dtype, shape and bits as Original.

\emph{Argument.} Let $L$ be the logits of a chunk. In both routes, the implementation computes $L$ with the same operands (the same zero-padded coefficient tensor, the same prototype order), the same row count $m$, and the same image chunks as upstream. The chunks follow upstream's fixed budget of $2^{27}$ mask pixels and do not depend on free memory, so by (iii) $L$ is identical. Given identical $L$, the remaining quantities are:
\begin{itemize}
  \item the sign pattern $[L > 0]$ inside $W_a$, which equals the cropped mask because $W_a$ is computed from the same box coordinates in the same dtype as upstream and, by (i), every grid coordinate is exact in that dtype (Sec.~\ref{sec:background});
  \item $|M_a|$, $I_{g,a}$ and $|G_g|$, which by (ii) are non-negative integers at most $\npx \le 2^{24}$ and hence exact FP32 values in any summation order. Upstream obtains them as exact FP32 integers (FP16 block products of at most 2048 ones, FP32 off CUDA, accumulated in FP32; the int64 area before Fixed). The crop-window method computes the same integers by int32 prefix sums, by exact FP16 per-row products with FP32 row sums, or by upstream's own code;
  \item the final division $I / \max(|G| + |M| - I, 1)$ and the mean with the box term, which apply the same IEEE operations to identical FP32 operands, with the cast to the output dtype at the same point as upstream.
\end{itemize}
Hence the output equals upstream's bit for bit. Outside the supported domain, Original runs and the claim holds trivially. The domain check was added after an external review of an earlier revision found inputs on which that revision differed from upstream or raised an error (BF16 boxes near a crop boundary; BF16 boxes on a tall grid in the row-block path; CPU autocast; a grid above $2^{24}$ pixels; FP64 boxes). These are regression tests in the code release, together with random cases that force each route.

Condition (iii) is an assumption that the implementation cannot enforce. Selection uses \code{topk}, whose order for tied values PyTorch does not guarantee; both methods share this code, so a tie is resolved by the execution, not by the crop-window method. In a training loop, upstream retries assignment one image at a time after a CUDA out-of-memory (OOM) error; if only one of two compared runs hits that error, the GEMM shapes differ. The end-to-end equality in Sec.~\ref{sec:exp} is therefore an experimental observation, not a consequence of the proposition.

The argument does not establish equality of $L$ across machines. cuBLAS guarantees bitwise reproducibility only for the same toolkit version, architecture and SM count, with a single active stream~\cite{nvidia2026cublasrepro}, and kernels selected by shape can change results with the problem size~\cite{he2025defeating}. A different GPU, driver or PyTorch build can change upstream's own bits. Our claim is therefore scoped: on a given machine and software stack, the crop-window method returns exactly what the original returns on that machine, because it never changes the GEMM.

The memory tier is $b = \min(27, \max(23, \lfloor \log_2 (f/4) \rfloor))$ with $f$ half of the free device memory minus 32\,MiB on CUDA (and $f = 2^{27}$ otherwise). It sets the run size of the window route ($2^{b-5}$ pixels), the number of grid rows per row-block product (an FP16 product of exact counts), and the chunk size of the ground-truth area. None of these affects $L$ or any rounding. The peak of one chunk's logits therefore equals upstream's (about $2^{27}$ elements); the savings come from removing upstream's other full-size temporaries.

\subsection{A pitfall: chunking at low memory tiers}
\label{sec:pitfall}

We call the earlier memory-dependent chunking scheme r5. It predates the previous file \code{d0a500d3ec1223e2} and used the memory tier for a second purpose: the GEMM chunk budget was $2^{b}$ instead of $2^{27}$, which shrank the logits at low memory tiers. Under this rule, a chunk boundary can fall between two images that upstream places in one chunk, and the later image then forms a chunk with its own, smaller $m$. Changing $m$ can change the logit bits, even with the same coefficients and prototypes. On GB10 the row-count probe found a change between $m=1$ and $m\ge2$ under AMP, and between $m\le16$ and $m\ge17$ in FP32. CPU comparisons in that probe were equal. The regenerated shape-sensitivity measurements in Table~\ref{tab:mechanism} confirm these row-count boundaries with standard normal operands.

The r5 chunking scheme differed from Original in 33 of 90 cancellation-prone CUDA runs: none at the normal memory tier, 15 at memory tier $b=23$ and 18 at memory tier $b=25$. The crop-window method differed in none of those 90 runs. Both schemes matched in all 15 CPU runs (Table~\ref{tab:pitfall}). These results show why end-to-end equality alone cannot establish bit-identity. The crop-window method preserves upstream's logit chunks at every memory tier.

\begin{table}[tbp]
\centering
\caption{Sensitivity of the logit GEMM to its shape on GB10, regenerated with \code{gemm\_shape\_probe.py} using standard normal operands. Top: shape changes for one input with 80 rows. Bottom: differing elements and mask sign flips over 300 inputs.}
\label{tab:mechanism}
\footnotesize\setlength{\tabcolsep}{3pt}
\begin{tabular}{lll}
\toprule
Change & FP16 (AMP) & FP32 (CUDA) \\
\midrule
batch count (one by one, halves) & 0 elements differ & 0 elements differ \\
row count $m$ (1--79 vs.\ 80) & only $m=1$ differs & $m\le16$ differ; $m\ge17$ equal \\
zero rows (+13), row permutation & 0 elements differ & 0 elements differ \\
column count $n=\npx-1$ & \num{4348} elements differ & 0 elements differ \\
column slice 5000:9001 alone & 713 elements differ & 0 elements differ \\
column sweep & $n\in\{511,513,1023,1025,4095,4097,25599\}$ differ & only $n=1$ differs \\
\bottomrule
\end{tabular}

\vspace{0.6em}
\begin{tabular}{lrrr}
\toprule
Comparison & Elements & Elements differ & Sign flips \\
\midrule
FP16, $m=1$ vs.\ $m=40$ & \num{61440000} & \num{31558} & 1 \\
FP32, $m=1$ vs.\ $m=40$ & \num{61440000} & \num{42828566} & 2 \\
FP32, $m=4$ vs.\ $m=40$ & \num{245760000} & \num{171281390} & 2 \\
FP32, $m=7$ vs.\ $m=40$ & \num{430080000} & \num{299774207} & 6 \\
\bottomrule
\end{tabular}
\end{table}

\begin{table}[tbp]
\centering
\caption{Equality with Original on cancellation-prone synthetic inputs (bitwise, same machine). CUDA: FP32 and AMP $\times$ three memory tiers (normal, forced $b=23$, forced $b=25$) $\times$ 3 seeds $\times$ 5 settings.}
\label{tab:pitfall}
\footnotesize
\begin{tabular}{lrrl}
\toprule
Device & Configurations & r5 chunking scheme & Crop-window \\
\midrule
CPU (GB10 host) & 15 & 0 differ & 0 differ \\
CUDA (GB10) & 90 & 33 differ (all at forced $b=23$ or $b=25$) & 0 differ \\
\bottomrule
\end{tabular}
\end{table}

\subsection{Alternatives}

Computing logits only for window columns or row bands changes the GEMM column count, which altered FP16 logit bits in the regenerated probe (Table~\ref{tab:mechanism}). Per-anchor dot products with gathered prototypes also change the summation order. Summed-area tables cannot be shared across predicted masks because each anchor has different coefficients.

\section{Experiments}
\label{sec:exp}

\subsection{Setup}

All crop-window timing and memory results below use the RTX 5080; GB10 is used for exactness tests. The GPU was idle at every timing stage gate. We use mean average precision (mAP) for the validation metric. We use s/it for seconds per iteration and ms/it for milliseconds per iteration. Allocated memory is tensor memory in use; reserved memory is the memory held by the caching allocator. Per-call synthetic benchmarks use boolean masks and check bitwise equality before timing. Time is the minimum over interleaved rounds measured with CUDA events; peak memory is the increase in \code{max\_memory\_allocated} during a call. The synthetic workload labels identify the input families in the archived benchmark outputs. Per-call benchmarks feed the assigner synthetic tensors (random coefficients and prototypes, elliptical ground-truth masks, up to 40 candidate anchors per ground truth with jittered boxes). The workloads are: \emph{small}, 10--40 objects of 10--60\,px per image; \emph{large}, 5--60 objects of 100--600\,px; \emph{medium}, 2--6 objects of 120--440\,px; \emph{mixed}, 50 objects of 10--30\,px plus 2 of 500--620\,px; \emph{tiny}, 330 objects of 8--20\,px; and \emph{huge}, one ellipse inscribed in the full grid. Sizes are the nominal side length in input pixels; except for \emph{huge}, each ellipse axis is that length times an independent factor drawn from $[0.7, 1)$. The \emph{huge} axes span the grid without this factor. The workload names are labels, not COCO classes: by COCO mask area, \emph{small} is 65.9\% small and 34.1\% medium, \emph{tiny} and the 50 small objects of \emph{mixed} are all small, and \emph{medium} and \emph{large} are 97.2\% and 94.7\% large.

The synthetic training experiment uses yolo26n-seg at 640\,px under AMP for 100 iterations, with three repetitions per arm. The model with 80 classes has \num{3126280} parameters, \num{3147710} state-dict elements and 134 batch-normalization layers. Table~\ref{tab:env} separates the timing and exactness environments.

\begin{table}[tbp]
\centering
\caption{Environments for the crop-window method. Fixed uses the same assigner method as Ultralytics 8.4.226.}
\label{tab:env}
\footnotesize\setlength{\tabcolsep}{3pt}
\begin{tabular}{lll}
\toprule
Property & Timing & Exactness \\
\midrule
GPU & RTX 5080 & GB10 \\
Role & Timing and memory & Exactness \\
Compute capability & 12.0 & 12.1 \\
GPU memory & 15.6\,GiB & 121.6\,GiB (unified) \\
Driver & 615.71.09 & 580.173.02 \\
PyTorch & 2.7.1+cu128 & 2.14.1+cu130 \\
cuDNN & 90701 & 92400 \\
Python & 3.11.18 & 3.12.3 \\
OS / architecture & Ubuntu 26.04.1 / x86\_64 & Ubuntu 24.04.4 / aarch64 \\
CPU count / RAM & 28 / 30.4\,GiB & 20 / 121.6\,GiB \\
Ultralytics & 8.4.220 / 8.4.220 + area fix & 8.4.220 / 8.4.226 \\
\bottomrule
\end{tabular}

\end{table}

\subsection{Per-call time and peak memory}

Table~\ref{tab:percall} reports the crop-window method on the RTX 5080. At 640\,px and batch 8 under AMP, small objects take 2.0\,ms against 6.1\,ms for Fixed, and large objects take 5.6\,ms against 7.8\,ms. In FP32, large objects at the same size take 9.4\,ms against 9.3\,ms; the plain dense route offers little saving. At low memory tiers, large objects at batch 8 and 640\,px take 9.4\,ms in FP32 at both $b=25$ and $b=23$; under AMP they take 5.5 and 6.2\,ms respectively, versus 5.6\,ms at the normal memory tier. Huge-object calls remain at 1.1\,ms in these low memory tier tests.

\begin{table}[tbp]
\centering
\caption{RTX 5080 synthetic per-call time (ms) / peak allocation increase (MiB). Boolean masks; normal memory tier. Every timed call was checked bitwise first.}
\label{tab:percall}
\footnotesize\setlength{\tabcolsep}{3pt}
\begin{tabular}{llccc}
\toprule
Workload, px, batch & AMP & Original & Fixed & Crop-window \\
\midrule
tiny, 640, bs\,8 & off & 96.5 / 2436 & 64.3 / 1832 & 10.8 / 922 \\
tiny, 640, bs\,8 & on & 88.7 / 2437 & 56.6 / 1431 & 7.0 / 521 \\
small, 640, bs\,8 & off & 11.0 / 1314 & 7.2 / 757 & 2.7 / 495 \\
small, 640, bs\,8 & on & 9.9 / 1313 & 6.1 / 604 & 2.0 / 268 \\
mixed, 640, bs\,8 & off & 16.8 / 1286 & 10.7 / 944 & 4.7 / 554 \\
mixed, 640, bs\,8 & on & 15.0 / 1286 & 9.0 / 714 & 3.6 / 324 \\
medium, 640, bs\,8 & off & 2.4 / 392 & 1.7 / 178 & 1.8 / 178 \\
medium, 640, bs\,8 & on & 2.2 / 392 & 1.5 / 110 & 1.4 / 110 \\
huge, 640, bs\,8 & off & 1.1 / 65 & 1.1 / 49 & 1.1 / 49 \\
huge, 640, bs\,8 & on & 1.1 / 66 & 1.1 / 50 & 1.1 / 50 \\
large, 640, bs\,8 & off & 14.3 / 1419 & 9.3 / 1031 & 9.4 / 1031 \\
large, 640, bs\,8 & on & 12.8 / 1420 & 7.8 / 780 & 5.6 / 553 \\
large, 640, bs\,16 & off & 25.5 / 1462 & 16.2 / 1052 & 16.3 / 1053 \\
large, 640, bs\,16 & on & 22.8 / 1461 & 13.6 / 796 & 9.3 / 581 \\
large, 1280, bs\,8 & off & 49.4 / 1880 & 31.4 / 1315 & 17.8 / 890 \\
large, 1280, bs\,8 & on & 44.9 / 1879 & 27.0 / 1016 & 15.6 / 560 \\
large, 1280, bs\,16 & off & 88.5 / 1942 & 56.6 / 1378 & 33.5 / 999 \\
large, 1280, bs\,16 & on & 80.6 / 1942 & 48.8 / 1079 & 29.4 / 671 \\
small, 1280, bs\,16 & off & 70.5 / 1458 & 45.6 / 1021 & 10.4 / 607 \\
small, 1280, bs\,16 & on & 64.2 / 1458 & 39.3 / 791 & 7.2 / 373 \\
medium, 640, bs\,32 & on & 7.5 / 1419 & 4.9 / 422 & 3.4 / 399 \\
medium, 640, bs\,64 & on & 12.5 / 1426 & 8.0 / 777 & 5.4 / 656 \\
huge, 640, bs\,32 & on & 2.1 / 261 & 1.7 / 198 & 1.7 / 198 \\
huge, 640, bs\,64 & on & 3.7 / 523 & 2.8 / 397 & 2.9 / 397 \\
\bottomrule
\end{tabular}

\end{table}

\subsection{Training memory and speed}

Table~\ref{tab:train} reports reserved memory, peak allocation, minimum mean iteration time, and the range of training-step medians across repetitions. Reserved and peak memory were identical across the three repetitions. The loss trajectories matched Original repetition 1 in all 27 of 27 runs. The step median includes assignment and is the stable speed measure; the mean iteration time includes synthetic batch generation. At batch 8 the crop-window method has a lower step median but a higher minimum mean iteration time than both Fixed and Original, so these statistics should not be conflated.

\paragraph{Small-call replay.} We separately replayed six captured calls per setting at 224 and 320\,px with batch 8, and at 640\,px with batch 1, each with AMP on and off. We report the mean of the per-call minima over 30 interleaved rounds, after checking bitwise equality. At 224\,px with AMP, the row-block route takes 1.17\,ms against 0.996\,ms for Fixed, a ratio of 1.175; other settings take 0.93--1.01 times Fixed's time.

\begin{table}[tbp]
\centering
\caption{RTX 5080 synthetic training, yolo26n-seg, 640\,px, AMP, 100 iterations, three repetitions. Reserve is iteration 0 $\to$ 30 $\to$ last (GiB); peak allocation is GiB; iteration and step times are seconds. Iteration time is the minimum mean over repetitions; step values are the range of per-run medians.}
\label{tab:train}
\footnotesize\setlength{\tabcolsep}{3pt}
\begin{tabular}{llcccc}
\toprule
Batch & Arm & Reserve & Peak & Min s/it & Step median \\
\midrule
8 & Original & 3.65 $\to$ 5.65 $\to$ 6.65 & 3.47 & 0.215 & 0.062 \\
8 & Fixed & 2.63 $\to$ 3.13 $\to$ 3.13 & 2.72 & 0.209 & 0.055--0.056 \\
8 & Crop-window & 2.37 $\to$ 2.63 $\to$ 2.63 & 2.38 & 0.217 & 0.048 \\
16 & Original & 5.81 $\to$ 11.72 $\to$ 11.72 & 5.40 & 0.285 & 0.102--0.103 \\
16 & Fixed & 4.83 $\to$ 5.83 $\to$ 5.83 & 4.77 & 0.271 & 0.090 \\
16 & Crop-window & 4.68 $\to$ 5.68 $\to$ 5.68 & 4.34 & 0.262 & 0.076--0.077 \\
32 & Original & 9.71 $\to$ 10.72 $\to$ 10.72 & 9.31 & 0.437 & 0.197--0.198 \\
32 & Fixed & 9.35 $\to$ 9.37 $\to$ 9.62 & 8.72 & 0.402 & 0.172--0.174 \\
32 & Crop-window & 8.93 $\to$ 8.94 $\to$ 8.94 & 8.28 & 0.379 & 0.147--0.148 \\
\bottomrule
\end{tabular}

\end{table}

\subsection{Equality}

\paragraph{Per call on GB10.} Against both Ultralytics 8.4.226 and 8.4.220, the suite completed 87 CPU, 522 CUDA and 6 flat-index runs, with zero mismatches. Of these 615 runs, 510 used the boolean-mask fast path and 105 used fallback. Against 8.4.226, the CUDA suite exercised 198 plain dense fast-path runs, 90 fallback runs, 126 row-block runs and 108 window runs. Edge tests passed 67 of 67 on CPU and 67 of 67 on CUDA; the tests also passed against 8.4.220. Separate non-boolean-mask checks, which run Original through fallback, matched in 36 CPU and 72 CUDA bit checks. Cancellation-prone tests against 8.4.220 matched in 15 CPU and 90 CUDA runs.

An adversarial test against 8.4.226 completed 1680 calls with zero mismatches and zero errors, covering forced dense and window routes, forced memory tiers $b=14$ (below the production minimum) and $b=23$, int64 indices, FP32 highest/high/medium settings and AMP. The non-boolean CUDA memory probe failed inside the upstream method before invoking the patch; its memory comparison is unavailable and is not counted as a patch failure.

\paragraph{Training.} On the RTX 5080, all 27 synthetic training runs had identical loss trajectories. The COCO runs below compare per-call outputs, validation results and checkpoint tensors for the crop-window method. These measurements provide observed equality on the tested executions, subject to the same-machine assumptions in Sec.~\ref{sec:exact}.

\subsection{COCO}
\label{sec:coco}

We used COCO~\cite{lin2014coco} val2017 with pretrained yolo26-seg models on the RTX 5080. The training subset contains 4000 images and 29{,}123 instances; validation uses 1000 images and 7{,}212 instances. Per-call captures use 256 training images with 1{,}814 instances and 64 validation images with 545 instances. This split and short fine-tuning assess equality and computational cost rather than standard COCO accuracy.

\paragraph{Per call.} Across the 16 capture settings, all 1{,}061 calls matched bitwise for both Fixed and the crop-window method, with zero fallback calls and zero NaN calls. These counts include settings affected by upstream out-of-memory recovery. Table~\ref{tab:coco-percall} follows the reporting rule below and excludes the recovered batch-16 timing rows. Routes were predominantly crop window, with occasional dense calls, mostly during validation. The excluded yolo26n-seg 1280\,px batch-16 capture also included 12 row-block calls during out-of-memory recovery. Every timed replay was checked bitwise before timing. Each reported time is the mean over six replayed calls of the per-call minimum over 20 interleaved rounds.

The yolo26m-seg 640\,px FP32 and yolo26n-seg 1280\,px AMP batch-16 settings did not fit on the 16\,GB card; only their batch-8 timings are reported. The yolo26m-seg 1280\,px AMP batch-8 setting also ran out of memory; its replay row is reported as batch 4, the recovered training batch. Low memory tiers were exercised during real training: some calls used $b=25$ or $b=23$ instead of $b=27$. In the yolo26m-seg 1280\,px capture, whose training batch was 4 and validation batch was 8, 104 of the 144 calls used $b=23$; all were bit-identical. The memory tier changes counting workspaces, not the logit product.

\begin{table}[tbp]
\centering
\caption{RTX 5080 COCO replay time (ms) / peak allocation increase (MiB), mean of per-call minima over 20 rounds for six calls. Model letters denote yolo26n/s/m-seg. OOM settings have no reported timing.}
\label{tab:coco-percall}
\footnotesize\setlength{\tabcolsep}{3pt}
\begin{tabular}{llccc}
\toprule
Model, px, batch & AMP & Original & Fixed & Crop-window \\
\midrule
n, 640, bs\,8 & on & 5.33 / 1080.6 & 3.42 / 312.5 & 1.88 / 252.0 \\
n, 640, bs\,8 & off & 5.96 / 1080.1 & 4.05 / 491.1 & 2.20 / 442.7 \\
n, 640, bs\,16 & on & 8.38 / 1377.4 & 5.33 / 506.2 & 2.80 / 331.0 \\
n, 640, bs\,16 & off & 9.19 / 1378.9 & 6.13 / 668.2 & 3.27 / 574.1 \\
n, 1280, bs\,8 & on & 14.39 / 1345.4 & 9.33 / 715.2 & 3.55 / 347.5 \\
n, 1280, bs\,8 & off & 15.95 / 1348.8 & 10.88 / 950.7 & 4.48 / 594.4 \\
s, 640, bs\,8 & on & 5.34 / 1083.6 & 3.43 / 313.4 & 1.86 / 250.2 \\
s, 640, bs\,8 & off & 5.99 / 1086.1 & 4.07 / 494.0 & 2.20 / 444.7 \\
s, 640, bs\,16 & on & 8.49 / 1373.1 & 5.42 / 504.5 & 2.76 / 325.2 \\
s, 640, bs\,16 & off & 9.18 / 1378.2 & 6.13 / 667.9 & 3.26 / 570.4 \\
m, 640, bs\,8 & on & 5.28 / 1050.6 & 3.38 / 310.8 & 1.88 / 245.3 \\
m, 640, bs\,8 & off & 5.81 / 1050.4 & 3.92 / 477.6 & 2.19 / 431.9 \\
m, 640, bs\,16 & on & 8.22 / 1381.9 & 5.16 / 507.7 & 2.80 / 332.7 \\
m, 1280, bs\,4 & on & 10.03 / 1203.9 & 6.58 / 472.7 & 2.56 / 281.0 \\
m, 640, bs\,16 & off & \multicolumn{3}{c}{OOM} \\
n, 1280, bs\,16 & on & \multicolumn{3}{c}{OOM} \\
m, 1280, bs\,8 & on & \multicolumn{3}{c}{OOM; reported at batch 4 above} \\
\bottomrule
\end{tabular}

\end{table}

\paragraph{Training speed.} Each arm was run for one epoch on 256 images, with three repeats in rotated order. The statistic is the minimum over repeats of each run's median s/it; memory is the minimum over repeats. Table~\ref{tab:coco-speed} reports all arms. The crop-window method has the lowest s/it and peak allocation in these settings. For yolo26m-seg at 640\,px and batch 8, however, its reserved memory is higher than that of Fixed despite its lower allocation peak.

\begin{table}[tbp]
\centering
\caption{RTX 5080 COCO training at 640\,px under AMP: minimum per-run median s/it over three rotated repeats; reserved first $\to$ last and maximum allocated memory in MiB.}
\label{tab:coco-speed}
\footnotesize\setlength{\tabcolsep}{3pt}
\begin{tabular}{lllccc}
\toprule
Model & Batch & Arm & s/it & Reserve & Max alloc. \\
\midrule
n & 8 & Original & 0.0490 & 2938 $\to$ 6982 & 3330 \\
n & 8 & Fixed & 0.0452 & 2152 $\to$ 3192 & 2314 \\
n & 8 & Crop-window & 0.0430 & 2092 $\to$ 3132 & 2204 \\
n & 16 & Original & 0.0715 & 5716 $\to$ 9810 & 5095 \\
n & 16 & Fixed & 0.0659 & 4028 $\to$ 4954 & 4223 \\
n & 16 & Crop-window & 0.0618 & 4000 $\to$ 4802 & 4024 \\
s & 8 & Original & 0.0575 & 4230 $\to$ 8332 & 4597 \\
s & 8 & Fixed & 0.0540 & 3432 $\to$ 4268 & 3612 \\
s & 8 & Crop-window & 0.0515 & 3350 $\to$ 4186 & 3502 \\
m & 8 & Original & 0.0908 & 6854 $\to$ 10980 & 7418 \\
m & 8 & Fixed & 0.0873 & 5976 $\to$ 7088 & 6396 \\
m & 8 & Crop-window & 0.0853 & 6140 $\to$ 7252 & 6282 \\
\bottomrule
\end{tabular}

\end{table}

\paragraph{End to end.} yolo26n-seg was fine-tuned from COCO weights for three epochs under AMP with deterministic execution, with one run per arm. With \code{overlap\_mask} on, Original, its rerun, Fixed and the crop-window method produced identical \code{results.csv} values (maximum absolute difference 0.0), final validation results and last/best checkpoint tensor hashes (\code{1616af80f0e4cef5} / \code{1ca37c61d67b5d8d}). Table~\ref{tab:coco} includes the Original rerun so that the variation in its timing and reserve is visible. Each s/it is one run's median, not a repeated-run estimate.

With \code{overlap\_mask} off, Original and Crop-window were also identical, with last/best hashes \code{5aa713f03ae655f1} / \code{604069675d377d00}. Box mAP$_{50}$ and mAP$_{50\text{-}95}$ were 0.536098 and 0.383719; mask values were 0.508677 and 0.322553. Iteration time was 0.0505 versus 0.0457\,s, and first-to-last reserve was 2512 $\to$ 7368 versus 1956 $\to$ 2970\,MiB (Original versus Crop-window).

\begin{table}[tbp]
\centering
\caption{RTX 5080 COCO fine-tuning of yolo26n-seg for three epochs with \code{overlap\_mask} on. Reserve is first $\to$ last; s/it is the median of one run per arm.}
\label{tab:coco}
\footnotesize\setlength{\tabcolsep}{3pt}
\begin{tabular}{lcccc}
\toprule
Metric & Original & Original rerun & Fixed & Crop-window \\
\midrule
box mAP$_{50}$ & 0.535617 & 0.535617 & 0.535617 & 0.535617 \\
box mAP$_{50\text{-}95}$ & 0.383376 & 0.383376 & 0.383376 & 0.383376 \\
mask mAP$_{50}$ & 0.510745 & 0.510745 & 0.510745 & 0.510745 \\
mask mAP$_{50\text{-}95}$ & 0.324205 & 0.324205 & 0.324205 & 0.324205 \\
s/it & 0.0494 & 0.0493 & 0.0462 & 0.0440 \\
Reserve (MiB) & 2204 $\to$ 7090 & 2204 $\to$ 7060 & 1948 $\to$ 3036 & 1944 $\to$ 2958 \\
Train time (min) & 3.7 & 3.7 & 3.6 & 3.6 \\
Checkpoints equal & yes & yes & yes & yes \\
\bottomrule
\end{tabular}

\end{table}

\subsection{Upstream PR comparison on COCO128 and SpaceNet 7}
\label{sec:sn7}

These upstream-PR experiments run the PR implementation inside Ultralytics, comparing \emph{Main} with \emph{PR} on the RTX 5080. They cover COCO128 training at 640\,px and batch 8, accompanying synthetic workloads, and SpaceNet 7 tiles at 512\,px and batch 4. PR implements the same algorithm as the crop-window method, but these runs have no Crop-window arm and no Ultralytics 8.4.220 arm. Their harness and statistics differ from the RTX 5080 rerun, so they are reported separately from the preceding standalone results.

\paragraph{COCO128 and synthetic workloads.} COCO128 is a 128-image COCO segmentation subset, with the same images used for training and validation. Training uses five epochs, seed 0, deterministic execution and validation enabled. Table~\ref{tab:rtx5080} reports the accompanying synthetic per-call measurements, and Table~\ref{tab:rtx5080train} reports the COCO128 training comparison. The synthetic \emph{few} workload contains 1--3 objects of nominal side length 20--200\,px per image. The AMP training results are consistent with the RTX 5080 rerun: the median over upstream-PR repetitions is 0.0452\,s/it for Main and 0.0432\,s/it for PR, while the rerun minima over repetitions are 0.0452 and 0.0430\,s/it for Fixed and the crop-window method, respectively (Table~\ref{tab:coco-speed}).

\begin{table}[tbp]
\centering
\caption{Upstream-PR synthetic per-call time (median / minimum, ms), RTX 5080, 640\,px. Columns compare Main with PR. These results use a different statistic from Table~\ref{tab:percall}.}
\label{tab:rtx5080}
\footnotesize\setlength{\tabcolsep}{3pt}
\begin{tabular}{lcccc}
\toprule
Workload, px, batch & Main AMP & PR AMP & Main FP32 & PR FP32 \\
\midrule
small, 640, 8 & 6.092 / 6.045 & 2.071 / 2.032 & 7.143 / 7.129 & 2.655 / 2.639 \\
mixed, 640, 8 & 9.011 / 8.988 & 3.698 / 3.662 & 10.730 / 10.709 & 4.624 / 4.602 \\
tiny, 640, 8 & 56.845 / 56.789 & 7.077 / 7.038 & 64.373 / 64.335 & 10.793 / 10.770 \\
few, 640, 8 & 1.096 / 1.080 & 1.041 / 1.030 & 1.206 / 1.195 & 1.216 / 1.200 \\
medium, 640, 8 & 1.510 / 1.492 & 1.347 / 1.339 & 1.716 / 1.696 & 1.811 / 1.790 \\
large, 640, 8 & 7.836 / 7.809 & 5.615 / 5.584 & 9.309 / 9.274 & 9.431 / 9.372 \\
huge, 640, 8 & 1.085 / 1.074 & 1.097 / 1.088 & 1.083 / 1.074 & 1.096 / 1.084 \\
small, 640, 16 & 10.403 / 10.373 & 2.847 / 2.812 & 12.337 / 12.281 & 3.980 / 3.918 \\
large, 640, 16 & 13.656 / 13.610 & 9.354 / 9.335 & 16.222 / 16.204 & 16.313 / 16.298 \\
\bottomrule
\end{tabular}
\end{table}

\begin{table}[tbp]
\centering
\caption{Upstream-PR training on COCO128, RTX 5080, yolo26n-seg, 640\,px, batch 8. Training uses five epochs, seed 0, deterministic execution and validation enabled. s/it is reported per repetition, with 65 timed iterations per repetition. Assigner ms/it is the summed time in \code{pair\_overlaps} per iteration. Allocation and reserve are MiB.}
\label{tab:rtx5080train}
\footnotesize\setlength{\tabcolsep}{3pt}
\begin{tabular}{llccc}
\toprule
Precision & Arm & s/it (three runs) & Assigner ms/it & Alloc. / reserve \\
\midrule
AMP & Main & 0.0456, 0.0452, 0.0450 & 5.95 & 2368.34 / 3454.00 \\
AMP & PR & 0.0436, 0.0432, 0.0431 & 4.41 & 2292.70 / 3456.00 \\
FP32 & Main & 0.0546, 0.0543, 0.0547 & 6.68 & 3862.44 / 6796.00 \\
FP32 & PR & 0.0529, 0.0532, 0.0533 & 5.31 & 3769.72 / 6794.00 \\
\bottomrule
\end{tabular}
\end{table}

\paragraph{SpaceNet 7 data preparation.} SpaceNet 7~\cite{vanetten2021spacenet7} provides satellite imagery and building footprints under CC BY-SA 4.0. We split its 60 areas of interest (AOIs) by AOI with seed 0 into 48 training and 12 validation AOIs. Two months per AOI, with selected cloud fractions at most 4.5\%, yield 120 images: 96 for training and 24 for validation. Three-channel images and normalized building polygons form a single-class segmentation dataset. The \code{tiles512} variant uses non-overlapping $512\times512$ tiles, padding the bottom or right edge when needed, for 480 tiles: 384 training and 96 validation.

Only polygon outer rings are retained. Pieces cut by a tile boundary with area below 3\,px$^2$ are dropped (3534 pieces); polygons wholly inside a tile are retained at any size. Four tiles without buildings are kept as background. The resulting labels contain 597{,}555 instances, with a cut building counted in each affected tile. Training contains 439{,}008 instances and validation 158{,}547. The mean, median, 95th percentile and maximum instances per tile are 1143.2, 611, 4310 and 12{,}168 for training, and 1651.5, 1214, 4199 and 8265 for validation. Median polygon area is 8\,px$^2$; the COCO-small share rounds to 100.0\% in both splits.

The SpaceNet 7 runs use PyTorch 2.7.1+cu128, and all 19 GPU idle checks passed.

\paragraph{SpaceNet 7 per-call replay.} We replayed 32 captured yolo26n-seg training calls at 512\,px and batch 4 for 30 interleaved rounds per precision. Table~\ref{tab:sn7-percall} reports the median over calls of each call's median CUDA-event time. Peak memory is the allocation increase during a call, summarized as its mean and maximum across calls. Every timed call was bit-identical to Main. PR used crop windows for 30 calls and plain dense computation for two calls in both precisions. A separate profile of 16 calls found a median of five stream synchronizations per call for both arms in each precision.

\begin{table}[tbp]
\centering
\caption{SpaceNet 7 replay on RTX 5080, yolo26n-seg, 512\,px, batch 4. Time is the median of per-call medians over 30 rounds for 32 calls; speed-up is against Main. Peak allocation increase is mean / maximum across calls (MiB). All outputs are bit-identical to Main.}
\label{tab:sn7-percall}
\footnotesize\setlength{\tabcolsep}{3pt}
\begin{tabular}{lllrrc}
\toprule
Precision & Arm & Routes & ms & Speed-up & Peak mean / max \\
\midrule
AMP & Main & dense 32 & 7.59 & 1.00 & 585.57 / 1683.94 \\
AMP & PR & crop 30, dense 2 & 3.12 & 2.43 & 332.72 / 895.12 \\
FP32 & Main & dense 32 & 8.26 & 1.00 & 639.88 / 1685.05 \\
FP32 & PR & crop 30, dense 2 & 3.37 & 2.45 & 515.59 / 896.46 \\
\bottomrule
\end{tabular}
\end{table}

\paragraph{SpaceNet 7 training A/B.} We trained yolo26n-seg from COCO weights for five epochs at 512\,px and batch 4, with seed 0, deterministic execution and validation enabled, using three repetitions per arm and precision. Table~\ref{tab:sn7-train} reports the median over repetitions of each run's median interval between batch starts after warm-up, the individual run medians, and the reported peak allocated and reserved memory. PR takes 0.1715 versus 0.1887\,s/it under AMP and 0.1750 versus 0.1934\,s/it in FP32, corresponding to the reported speed-ups of 1.10 and 1.11.

\begin{table}[tbp]
\centering
\caption{SpaceNet 7 training on RTX 5080, yolo26n-seg, 512\,px, batch 4, five epochs. Time is the median of three per-run medians (s/it); the individual medians are also shown. Allocator peaks are allocated / reserved memory (MiB).}
\label{tab:sn7-train}
\footnotesize\setlength{\tabcolsep}{3pt}
\begin{tabular}{llrcrc}
\toprule
Precision & Arm & s/it & Individual medians & Speed-up & Alloc. / reserve \\
\midrule
AMP & Main & 0.1887 & 0.1859, 0.1940, 0.1887 & 1.00 & 13850.99 / 15406 \\
AMP & PR & 0.1715 & 0.1713, 0.1715, 0.1758 & 1.10 & 11947.80 / 14380 \\
FP32 & Main & 0.1934 & 0.1951, 0.1934, 0.1871 & 1.00 & 13936.63 / 15466 \\
FP32 & PR & 0.1750 & 0.1742, 0.1750, 0.1761 & 1.11 & 11983.08 / 14500 \\
\bottomrule
\end{tabular}
\end{table}

\paragraph{SpaceNet 7 identity.} Each of the three PR repetitions in AMP and three in FP32 matched Main repetition 1 of the same precision: all 20 of 20 warm-up calls were bit-identical, the losses in \code{results.csv} were equal, and \code{last.pt} was equal. Main's own repetitions were also identical. These short runs assess computational cost and equality, without establishing segmentation quality.

\section{Related Work}

\paragraph{Mask-aware assignment and mask quality.} maIoU~\cite{oksuz2021maiou} is the closest prior work. It makes anchor assignment mask-aware in a YOLACT-based detector with adaptive training sample selection (ATSS)~\cite{zhang2020atss}. It reduces the cost by counting ground-truth mask pixels inside each anchor box with integral images, an exact computation. It measures a different quantity, the overlap of an anchor \emph{box} with the ground-truth mask, so there is no predicted-mask decode to restrict. In our setting, the predicted mask changes per anchor and must be decoded. We keep that decode at full size but restrict thresholding and counting to the box window. Mask Scoring R-CNN~\cite{huang2019maskscoring} regresses mask IoU, and its MMDetection implementation computes intersections inside the region of interest (RoI) box~\cite{mmdet2026maskioutarget}, with an approximate full-instance area. SparseInst~\cite{cheng2022sparseinst} matches with full-image mask costs.

\paragraph{Approximate mask costs.} Mask2Former~\cite{cheng2022mask2former} computes matching costs on a set of uniformly random points shared by all masks, instead of full masks (its losses use PointRend-style sampling~\cite{kirillov2020pointrend}), which saves memory but changes the cost; we keep the exact cost.

\paragraph{Exact box-restricted mask operations.} The COCO API skips run-length mask IoU for pairs whose boxes do not overlap~\cite{cocoapi2015maskapi}. Detectron2 pastes each mask only within its box on CPU and, on GPU, pastes full images in memory-bounded chunks~\cite{detectron2maskops}; the two strategies are separate code paths there. SOLOv2's Matrix NMS computes the pairwise mask IoU matrix with matrix operations~\cite{wang2020solov2}, the form used by the upstream assigner. Segment Anything avoids an int64 cast when summing masks~\cite{sam2023amg}, the same kind of saving as Fixed.

\paragraph{Exact, memory-efficient computation and reproducibility.} ``Exact but memory-efficient'' is a common framing in ML systems, e.g.\ FlashAttention~\cite{dao2022flashattention} and memory-efficient attention~\cite{rabe2021selfattention}. Reproducibility of cuBLAS results is limited to identical versions and hardware~\cite{nvidia2026cublasrepro}. Work on batch-invariant inference describes the dependence of a matrix product's bits on its shape through kernel selection~\cite{he2025defeating}. Reduction order likewise changes results across tensor-parallel sizes~\cite{zhang2026tbik}. Our pitfall is an instance of this effect in a computer-vision assigner. Allocator fragmentation is addressed at the system level by virtual-memory stitching~\cite{guo2024gmlake} and paged allocation~\cite{kwon2023pagedattention}; we instead remove the largest variable-size temporaries after the logit product at the source (the logits themselves remain).

\section{Limitations}

\begin{itemize}
  \item \textbf{Data, models and hardware.} The COCO reruns use a val2017 split and short fine-tuning. The upstream-PR comparisons use COCO128 with the same images for training and validation, and an AOI split of SpaceNet 7 with short building-segmentation training. These comparisons run inside Ultralytics against Main, without a Crop-window or 8.4.220 arm. The remaining experiments use synthetic data. End-to-end evaluation uses yolo26n-seg, while per-call checks also cover yolo26s/m-seg. Timing and memory measurements of the crop-window method use the RTX 5080, and the exactness tests use GB10. Other GPU models and Apple MPS need evaluation.
  \item \textbf{Scope of bit-identity.} Equality is against Original on the same hardware and software stack under the execution assumptions of Sec.~\ref{sec:exact}. It does not establish cross-machine equality or cover a training run in which only one arm takes upstream's out-of-memory retry. Non-boolean masks and other inputs outside the supported domain use Original and gain no speed.
  \item \textbf{Route selection.} The route rule has not been ablated across hardware. A poor route choice can increase time without changing output. In the synthetic dense-route cases, the crop-window method trails Fixed by about 0.1\,ms at the precision shown in Table~\ref{tab:percall}: large 640\,px FP32 at batch 8 (9.4 versus 9.3\,ms) and batch 16 (16.3 versus 16.2\,ms), medium batch 8 FP32 (1.8 versus 1.7\,ms), and huge batch 64 AMP (2.9 versus 2.8\,ms).
  \item \textbf{Memory and batch limits.} The logit product retains upstream's $2^{27}$-element chunk budget. Batch-16 yolo26m-seg 640\,px FP32 and yolo26n-seg 1280\,px AMP did not fit on the 16\,GB card; yolo26m-seg 1280\,px AMP is reported at batch 4 because batch 8 ran out of memory. Lower peak allocation does not imply lower allocator reserve: for yolo26m-seg 640\,px batch 8, Crop-window first/last reserve is 6140/7252\,MiB versus 5976/7088\,MiB for Fixed, while maximum allocation is 6282 versus 6396\,MiB.
  \item \textbf{Small calls.} At 224\,px, batch 8 under AMP, the row-block route takes 1.17\,ms versus 0.996\,ms for Fixed, a ratio of 1.175; the peaks are 38 versus 50\,MiB. Other tested small cases take 0.93--1.01 times Fixed's time. These measurements average six captured calls using per-call minima over 30 rounds, and all outputs are bit-equal.
\end{itemize}

\section{Conclusion}

Mask-aware label assignment in Ultralytics YOLO26-seg can be made faster without changing a single output bit on the same machine and software stack. The crop-window method keeps the full-grid logit GEMM exactly as upstream computes it and restricts only the thresholding and counting that follow. On synthetic training data, all loss trajectories were identical. On COCO val2017 images, the crop-window method reduced per-call cost and training-step time while preserving per-call outputs, per-epoch results, validation metrics and checkpoint tensors. In a separate SpaceNet 7 experiment, PR inside Ultralytics reduced replay cost and training time relative to Main, with equal replay outputs, training losses and final checkpoints. That experiment evaluates PR rather than the crop-window method. The gains depend on the route and workload, with a measured regression on small AMP calls. The cancellation-prone tests support preserving the upstream logit product, including its shape and chunking, even when end-to-end training appears unchanged.

\section{Code Availability}

The crop-window method is distributed as \code{pair\_overlaps\_patch.py} (SHA-256 prefix \code{eb84ad6ce01aa76d}). It implements the same algorithm as the PR commit and checks the installed upstream source hash before enabling itself. The code, benchmark and equality scripts, and their raw results are available at \url{https://github.com/darkstar1227/bit-exact-mask-assigner}. The RTX 5080 upstream-PR results are available at \url{https://github.com/darkstar1227/bit-exact-mask-assigner/tree/main/experiments/rtx5080-bench}.

\section*{AI-Use Disclosure}
The author used generative AI tools (Anthropic Claude through Claude Code, and OpenAI Codex) primarily to help write code for experiments and tests, including experiment automation. The tools also assisted with literature search and manuscript drafting and editing. The author set the research direction and approved the experimental design, reviewed the code and outputs, and verified the reported results. The author takes full responsibility for the research and manuscript. The AI tools are not authors.

\bibliographystyle{unsrturl}
\bibliography{refs}

\end{document}